\documentclass[conference]{IEEEtran}
\usepackage{times}
\usepackage[numbers,sort&compress]{natbib}
\usepackage{multicol}
\usepackage[bookmarks=true]{hyperref}
\usepackage{graphicx}
\usepackage{amsmath,amssymb}
\usepackage{booktabs}
\usepackage{xcolor}
\usepackage{tikz}
\usetikzlibrary{positioning,arrows.meta}

\usepackage{cleveref}

\newcommand{\mytitle}{Think Slow, Act Fast: Distilling Slow Frontier Agents for Dynamic Manipulation}

\newcommand{\ours}{\textsc{Think Slow, Act Fast}}

\newcommand{\myfig}[1]{Figure~\ref{#1}}

\definecolor{charliecolor}{HTML}{1F6FEB} %
\definecolor{briancolor}{HTML}{8E44AD}   %
\definecolor{oscarcolor}{HTML}{00A6C8}   %
\definecolor{ambacolor}{HTML}{D6336C}    %

\newif\ifshowcomments
\showcommentsfalse

\ifshowcomments
  \newcommand{\charliec}[1]{\textcolor{charliecolor}{\small\bfseries\sffamily [Charlie: #1]}}
  \newcommand{\brianc}[1]{\textcolor{briancolor}{\small\bfseries\sffamily [Brian: #1]}}
  \newcommand{\oscarc}[1]{\textcolor{oscarcolor}{\small\bfseries\sffamily [Oscar: #1]}}
  \newcommand{\ambac}[1]{\textcolor{ambacolor}{\small\bfseries\sffamily [Amba: #1]}}
  \newcommand{\todo}[1]{{\color{red}[TODO: #1]}}
\else
  \newcommand{\charliec}[1]{}
  \newcommand{\brianc}[1]{}
  \newcommand{\oscarc}[1]{}
  \newcommand{\ambac}[1]{}
  \newcommand{\todo}[1]{}
  
\fi

\newcommand{\commentlegend}{}

\newcommand{\vlabel}[1]{{\color{gray}\textbf{[#1]}} } %

\begin{document}

\title{\mytitle}

\author{\IEEEauthorblockN{Yu Chan$^{*}$, Shao-Xiang Yuan$^{*}$, Wen-Ai Ho$^{*}$, Chen-Yu Lin$^{\dagger}$, Shao-Hua Sun$^{\dagger}$}
\IEEEauthorblockA{National Taiwan University\\
$^{*}$Equal contribution \quad $^{\dagger}$Equal advising}}

\maketitle
\commentlegend

\providecommand{\vlabel}[1]{{\color{blue}[#1]} }
\begin{abstract}
Frontier agents can solve manipulation tasks without task-specific training, but their inference latency prevents them from handling moving objects. We introduce \ours{} (TSAF): a real-to-sim-to-real framework that distills frontier agents into real-time visuomotor policies for dynamic manipulation. Our key insight is that pausing the simulation while the agent reasons lets it demonstrate dynamic tasks regardless of its latency. From a short real-world recording without expert demonstrations, TSAF reconstructs the task in simulation, where the agent demonstrates it while deciding how long the simulation advances between decisions. We augment demonstrations with perturbed object motion and distill them into a latency-aware policy deployed with simulated background patching. With 20 agent demonstrations per task, TSAF achieves 75\%, 65\%, and 45\% real-world success when catching a rolling ball, tossing a cube into a moving basket, and catching a bouncing ball. Thus, frontier agents can teach robots dynamic skills by reasoning at their own pace. Project page: \href{https://think-slow-act-fast.github.io/}{https://think-slow-act-fast.github.io/}.
\end{abstract}

\IEEEpeerreviewmaketitle

\section{Introduction}
\label{sec:intro}

Recent frontier agents, such as Astra \cite{openai2026gpt62} and Fable \cite{anthropic2026fable52}, have demonstrated remarkable capabilities in robotics. Leveraging visual understanding and spatial and physical reasoning, these agents can directly control robots and solve novel manipulation tasks without task-specific training \cite{agentaspolicy2026,bagherieh2026amp,wu2026emboharness}. However, their inference latency limits how quickly they can respond to changes in the environment. This poses a particular challenge for dynamic manipulation, where the time available to act depends on the motion of an object \cite{liao2026dynamicmanip,yao2026alohalightning}. For example, an agent may correctly identify where to intercept a rolling ball, yet issue its command after the ball has already passed that point.

Our key insight is that freezing the simulation while a frontier agent reasons allows the agent to demonstrate dynamic manipulation tasks regardless of its inference latency.
We introduce \textsc{Think Slow, Act Fast} (TSAF), a real-to-sim-to-real framework that distills frontier agents into visuomotor policies for real-time dynamic manipulation.
Building on agentic real-to-sim reconstruction \cite{chen2026agenticreal2sim}, TSAF first reconstructs task-relevant geometry and dynamics from short real-world recordings. For the \textit{Rolling Ball} task, the recording can show a failed interception or simply a ball rolling across the workspace. Neither scenario requires an expert demonstration. In the reconstructed environment, the simulator pauses while the agent selects an end-effector (EEF) command and resumes to execute it. Advancing the simulation by a fixed execution interval between decisions introduces a trade-off. Short intervals permit finer control but require more agent queries, while long intervals can cause the agent to miss an opportunity to act. We therefore introduce \emph{adaptive freezing}, which lets the agent select both its EEF command and how much simulated time should advance before its next decision.

Even with adaptive freezing, collecting demonstrations through repeated agent queries is costly. We extend object-centric demonstration augmentation \cite{mandlekar2023mimicgen,xue2025demogen} to dynamic manipulation by perturbing object motion and adapting robot trajectories accordingly. We use the augmented demonstrations to train a lightweight flow-matching visuomotor policy. For real-world deployment, we account for system latency during training \cite{liao2025dadp,wang2026chronos} and reduce the visual gap by patching static regions of real-world observations with their simulated appearance.

We evaluate the proposed \textsc{Think Slow, Act Fast} (TSAF) framework on three dynamic manipulation tasks with a 6-DoF robot arm. Given a task description and a short real-world recording of each object's motion, the frontier agent autonomously refines the reconstructed simulation through visual feedback, progressively improving its fidelity to the real-world environment without human intervention. Then, TSAF trains a policy from 20 successful agent demonstrations per task and the augmented demonstrations derived from them. On the real robot, TSAF learns policies that reliably intercept rolling balls, toss objects into moving baskets, and catch bouncing balls without human expert demonstrations. Our analysis shows that adaptive freezing matches the success rate of the best fixed interval while using fewer tokens. Demonstration augmentation further improves policy performance without additional agent queries.
These results demonstrate a different way of leveraging frontier agents for robotics by allowing them to reason at their own pace and distilling their behavior into policies that act at the speed of the physical world.
\begin{figure*}[ht!]
    \includegraphics[width=\textwidth]{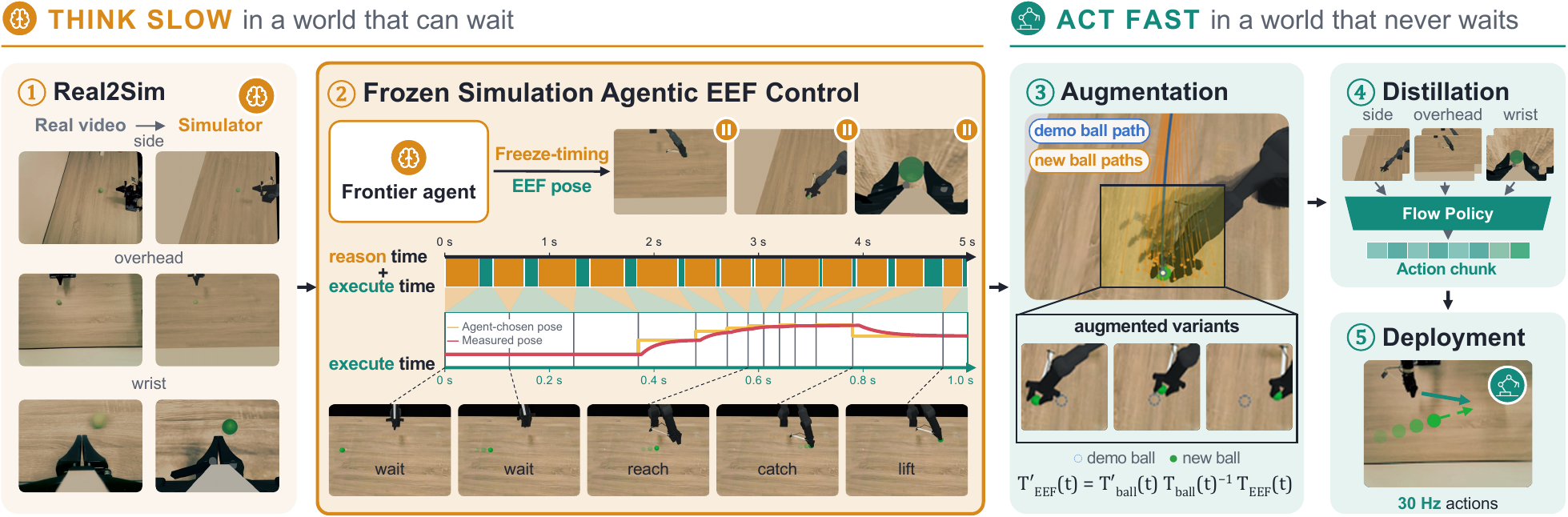}
    \caption{
    \textbf{Framework overview.} \textcolor[HTML]{CE8D38}{\textbf{Think Slow:}}
    (1)~A coding agent reconstructs the workspace, camera views, and object motion in simulation from a short real-world recording that contains no expert robot demonstration.
    (2)~At each decision, a frontier agent specifies an EEF target, gripper opening, and execution interval. Simulation time advances during execution and pauses while the agent reasons. \textcolor[HTML]{40887B}{\textbf{Act Fast:}}
    (3)~Successful demonstrations are retargeted to perturbed object trajectories while preserving the demonstrated object-to-EEF pose relationship in the control targets.
    (4)~A flow-matching visuomotor policy learns from the original and augmented demonstrations.
    (5)~The policy runs on the physical robot with background patching.
    }
    \label{fig:main_figure}
\end{figure*}

\section{Related Work}
\label{sec:related}

\textbf{Agentic robot control.}
Early approaches use language models to generate robot control programs \cite{liang2022codeaspolicies,huang2023voxposer,lin2026physcap}, while recent methods enable frontier agents to directly control robots through iterative reasoning and execution feedback \cite{tsui2026demofree,bagherieh2026amp,yu2026llm4robot,he2026astra}.
Although these agents can perform diverse manipulation tasks, their inference latency limits their ability to respond to rapidly changing environments \cite{tsui2026demofree,yang2026astranomy}.
We overcome this limitation by freezing the simulation during agent reasoning and distilling the generated demonstrations into real-time visuomotor policies.

\textbf{Learning dynamic manipulation.}
Dynamic manipulation requires precise coordination between robot actions and object motion, making human demonstrations particularly difficult to collect \cite{zhou2026staticnotenough}.
Conventional teleoperation is limited by human reaction time \cite{chen2007teleop,zhao2023act,zhou2026staticnotenough}, while alternative interfaces face challenges such as visual occlusions and unreliable motion tracking \cite{yao2026alohalightning,chi2024umi,wang2026umi3d}.
Although recent methods alleviate these challenges by adapting static demonstrations to dynamic settings \cite{liao2026dynamicmanip,shin2026sido}, some tasks, such as catching a bouncing ball, are difficult to demonstrate statically.
Approaches based on reinforcement learning \cite{zhang2024catchit,lan2023dexcatch,abeyruwan2022isim2real,dambrosio2024tabletennis} and planning \cite{jin2026dynaforge} eliminate the need for human demonstrations but typically rely on task-specific reward or planner design.
Our approach instead uses frontier agents to generate demonstrations through direct robot control in simulation, reducing the reliance on both human demonstrations and task-specific algorithm design.

\textbf{Real-to-sim-to-real policy learning.}
Real-to-sim-to-real methods train policies in simulations environments reconstructed from real-world observations and deploy them on real robots.
Prior work uses this approach to improve policy robustness with reinforcement learning \cite{torne2024rialto}, to learn from human videos \cite{dan2025xsim,ren2026real2gym}, and to automate policy development with coding agents \cite{li2026agenticrsr,gu2026real2worlds2real}.
Reconstructed environments are also used to generate training data and to evaluate policies \cite{xu2026worldmirror,chen2026agenticreal2sim}.
While prior work has primarily focused on static manipulation tasks, dynamic manipulation additionally requires reconstructing object motion to reproduce time-sensitive interactions in simulation.
We address this challenge by enabling frontier agents to generate demonstrations for dynamic manipulation in reconstructed simulations.

\textbf{Visual sim-to-real gap.}
Prior work addresses the sim-to-real gap through domain randomization \cite{tobin2017dr}, high-fidelity simulation \cite{jia2025discoverse}, or learned image translation \cite{james2019rcan}.
Dynamic manipulation offers an opportunity to reduce this gap by distinguishing task-relevant moving objects from the static environment.
We exploit this property to replace static image regions with their simulated counterparts while preserving real observations of moving objects, without requiring learned image translation or real-world fine-tuning.

\section{Method}
\label{sec:method}

Our key idea is to decouple agent reasoning time from robot execution time.
To realize this, we propose \ours{}, which consists of
five stages, as illustrated in \myfig{fig:main_figure}:
(1)~agentic real-to-sim reconstruction,
(2)~agentic control in frozen simulation,
(3)~demonstration augmentation,
(4)~policy distillation,
and (5)~real-world deployment.

\subsection{Agentic Real-to-Sim Reconstruction}
\label{sec:real2sim}

\begin{figure*}[t]
    \centering
    \includegraphics[width=\linewidth]{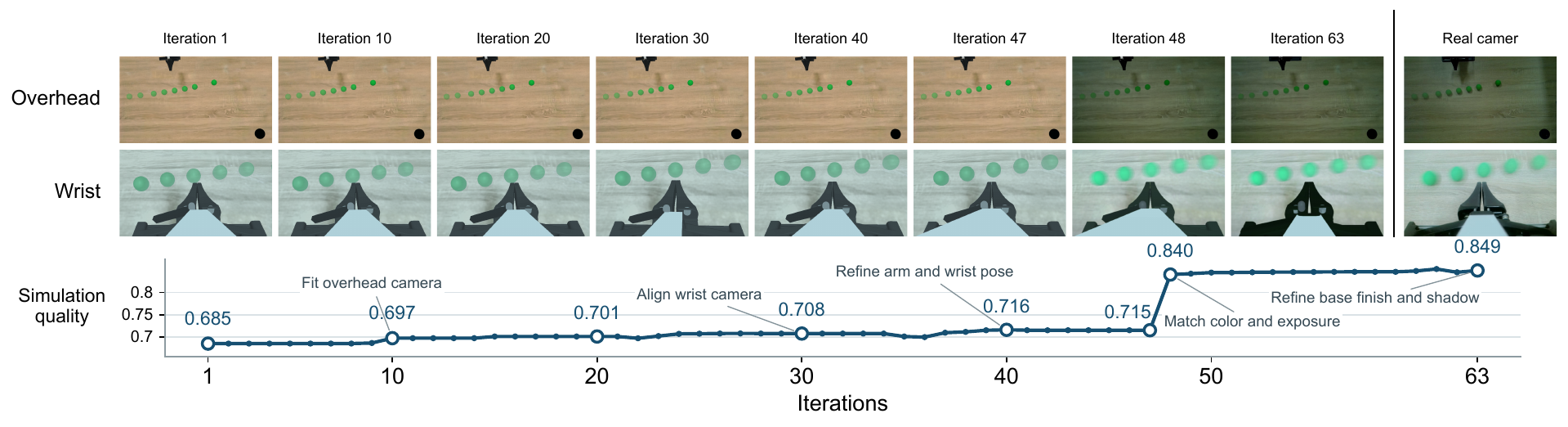}
    \caption{\textbf{Iterative refinement improves simulation fidelity.}
    The top panels compare simulated \textit{Rolling Ball} trajectories at selected iterations with real overhead and wrist camera views (rightmost column). The curve reports the mean structural similarity index (SSIM) between simulated and real trajectories averaged across three camera views. Mean SSIM rises from $0.685$ to $0.849$ over $63$ iterations, with the largest gain after color and exposure calibration at iteration $48$.}
    \label{fig:real2sim_quantitative}
\end{figure*}

We use the reconstruction capabilities of frontier coding agents~\cite{chen2026agenticreal2sim} to build a task-specific environment in MuJoCo~\cite{todorov2012mujoco}. The agent receives a short real-world recording from calibrated cameras, robot geometry, and a single prompt describing the task. The agent writes, executes, and iteratively refines code through visual feedback to reconstruct the workspace appearance and object motion, without human intervention. The robot can remain stationary during recording, as the cameras only need to capture the scene layout and task-relevant object motion. The agent iteratively refines the environment through visual feedback. \myfig{fig:real2sim_quantitative} tracks this refinement using mean structural similarity (SSIM) across three camera views, alongside renderings from selected iterations.

\subsection{Agentic Control in Frozen Simulation}
\label{sec:freeze}

Our key insight is that generating demonstrations for
dynamic manipulation does not require the demonstrator
itself to reason in real time.
We decouple the agent's reasoning time from the
physical execution time by freezing the simulation
during reasoning.

At each decision point, the agent observes camera images and the 3D position of the task-relevant object, then specifies a target EEF pose, a gripper opening, and an execution interval $\Delta t$. The simulation advances by $\Delta t$ while the arm tracks the inverse kinematics (IK) solution, then freezes until the next command. The recorded demonstration therefore excludes the agent's reasoning latency while preserving the task dynamics.

\textbf{Adaptive freezing.}
In addition to deciding what action to take, the agent
decides when to reason again by choosing $\Delta t$.
Shorter intervals allow finer temporal coordination
and pose refinement, while longer intervals reduce
unnecessary reasoning calls.

\subsection{Demonstration Augmentation}
\label{sec:aug}

Because agent decisions is costly, we augment successful demonstrations by retargeting them to new object trajectories, an approach inspired by MimicGen~\cite{mandlekar2023mimicgen}. Let $T_{\mathrm{EEF}}(t), T_{\mathrm{obj}}(t) \in \mathrm{SE}(3)$ denote the demonstrated poses of the EEF and object, respectively. For a perturbed object trajectory $T'_{\mathrm{obj}}(t)$, we preserve the relative pose between the EEF and the object by setting
$
T'_{\mathrm{EEF}}(t) =
T'_{\mathrm{obj}}(t)\,T_{\mathrm{obj}}(t)^{-1}\,T_{\mathrm{EEF}}(t).
$

We convert the retargeted poses to joint targets via an IK solver and execute them in simulator.

\subsection{Policy Distillation}
\label{sec:distill}

We distill the original and augmented demonstrations into a real-time policy trained with a flow-matching objective \cite{lipman2022flowmatching}.
The policy takes camera images and proprioceptive
observations as input and generates chunks of joint
and gripper targets, without relying on an object
detector or privileged simulator state.
During training, we apply photometric augmentation
and random cropping to improve robustness to visual
variation.

\subsection{Real-World Deployment}
\label{sec:deploy}

\textbf{Latency and delay.}
We account for camera delay $\delta_c$ and action-chunk inference latency
$\delta_i$ when constructing training samples, drawing on latency matching
and delay-aware policy training \cite{chi2024umi,liao2025dadp}.
For a sample at time $t$, we draw a delay for each camera and use only
frames that would have arrived by $t$. The target action chunk starts at
$t+\delta_i$, when the prediction is expected to be ready.
At deployment, we request a new chunk at every frame and discard actions
whose scheduled execution times have passed when the chunk arrives, as in
latency-aware action streaming \cite{xie2026dynamicvla}.
Following ACT's temporal ensembling \cite{zhao2023act}, we average
predictions from overlapping chunks for the same execution time.

\textbf{Sim-to-real transfer via background patching.}
Despite faithful reconstruction of the real-world environment (Sec.~\ref{sec:real2sim}), differences in lighting, shadows, and textures are difficult to avoid. To mitigate these discrepancies, we introduce \emph{background patching}, exploiting the fact that only the robot and the manipulated object move within an episode. At deployment, we compute the per-pixel RGB difference $\Delta$ between each frame and a reference image of the empty real-world scene. Pixels with $\Delta$ below a threshold $\tau$ are replaced with their simulated counterparts, preserving the real appearance of the robot and moving objects. This pixel-level operation requires no learned segmentation or additional neural network inference, adding negligible latency for dynamic manipulation.

\section{Experiments}
\label{sec:experiments}

\subsection{Dynamic Manipulation Tasks}
\begin{figure}
    \centering
    \includegraphics[width=\linewidth]{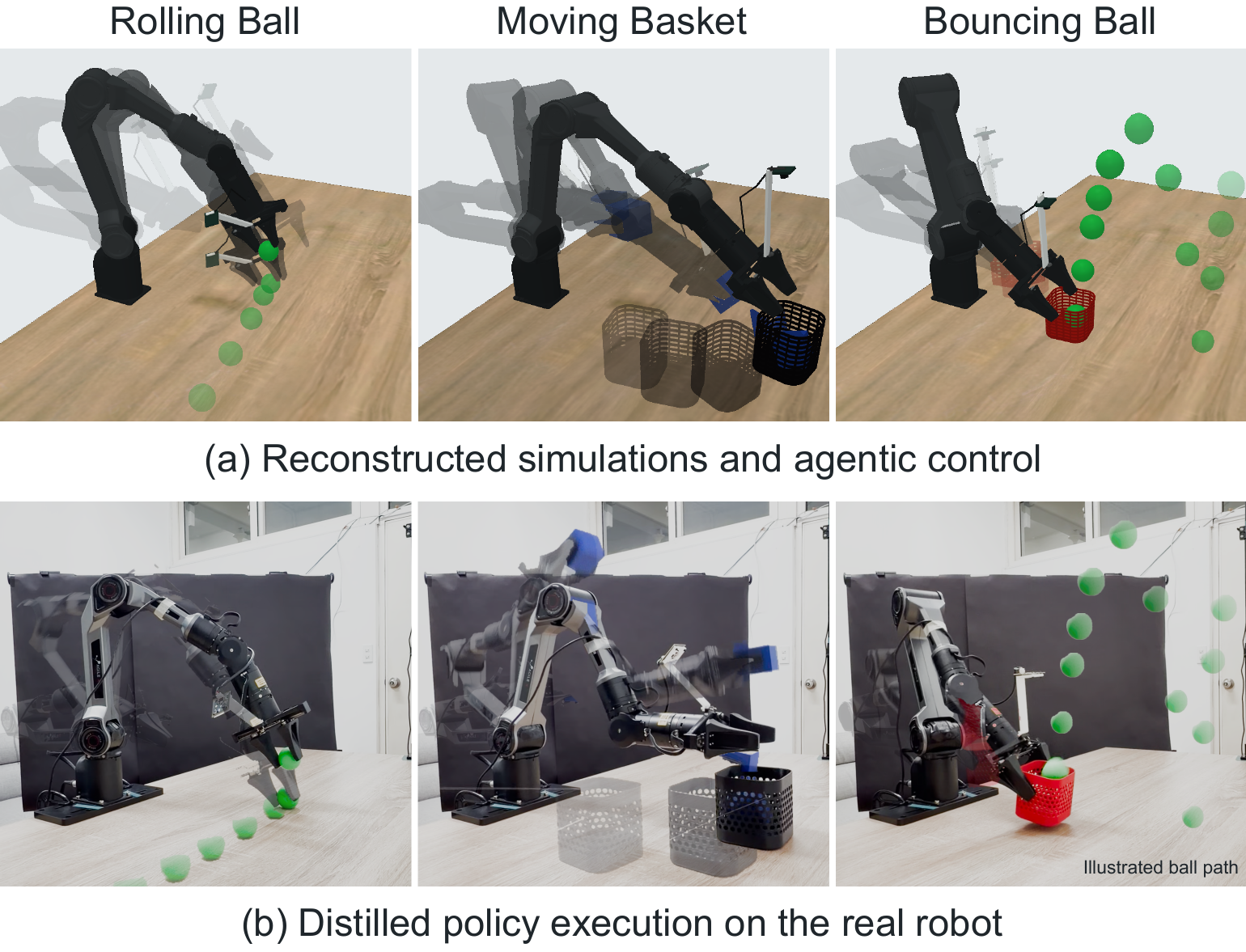}

    \caption{
    \textbf{Dynamic manipulation tasks in simulation and on the real robot.}
    (a) The agent collects demonstrations by commanding the simulated arm's
    EEF in each reconstructed scene.
    (b) The distilled policy executes the same tasks on the real robot.
    From left to right, \textit{Rolling Ball}: the robot intercepts and grasps a rolling ball at about 60\,cm/s;
    \textit{Moving Basket}: tosses a cube into a basket moving along a circular path;
    \textit{Bouncing Ball}: catches a
    vertically bouncing ball with a basket before the ball strikes
    the table twice.
    }
    \label{fig:real_tasks}
\end{figure}

As shown in \Cref{fig:real_tasks}, we evaluate our framework on three dynamic manipulation tasks that require robots to coordinate their actions with moving objects.

\textit{Rolling Ball.}
The goal is to catch a ball rolling across a table
at approximately 60\,cm/s.
The ball's motion leaves only a narrow time window
for coordinating arm motion and gripper closure.
Success is defined as catching and lifting the ball off the table without dropping it.

\textit{Moving Basket.}
The robot starts with a cube in the gripper, aiming
to toss it into a basket moving along a circular path.
The robot should actively chase the basket and
predict its position at the time of landing.
Success is defined as the cube landing and remaining
inside the basket.

\textit{Bouncing Ball.}
The robot uses a handheld basket to intercept a
bouncing ball.
The challenge is to track the ball's three-dimensional
trajectory and react to sudden changes in its motion
after a bounce.
Success is defined as catching and retaining the ball
inside the basket before its second contact with the table.

\textbf{Human teleoperation performance.}
We evaluate human teleoperation performance on the rolling
ball task with six experienced operators.
The operators achieve an average success rate of only 38\%,
illustrating the difficulty of coordinating robot actions
with moving objects in real time.

\subsection{Experimental Setup}
\label{sec:setup}

\textbf{Hardware and simulation.}
We use an AgileX PiPER 6-DoF arm with a parallel gripper and three 30\,fps RGB cameras (two Logitech C270 cameras and a wrist-mounted FIT0729 camera). Task environments are built in MuJoCo, and policies are trained and run inference on an NVIDIA RTX 3090.

\textbf{Agentic control.}
We use Codex powered by GPT-6.2 Astra \cite{openai2026gpt62} without task-specific training.
Through the frozen simulation interface (Sec.~\ref{sec:freeze}), each command advances the simulation by $n\times20$\,ms.
The median reasoning time is 5.6\,s per decision.
We collect 20 successful demonstrations per task.

\textbf{Demonstration augmentation.}
We augment 20 demonstrations to 1,000 per task (Sec.~\ref{sec:aug}). For \textit{Rolling Ball}, we perturb the initial ball position (within a 4\,cm radius), heading ($\pm8^\circ$), and speed ($\pm12\%$). For \textit{Moving Basket}, we perturb the trajectory center and radius (up to 3\,cm) and apply smooth radial perturbations (up to 1\,cm). For \textit{Bouncing Ball}, we perturb the initial horizontal velocity (uniformly within a disk of radius 0.10\,m/s) while keeping the launch position fixed. We adapt the robot trajectory through smooth horizontal translations.

\textbf{Policy and training.}
We distill the demonstrations into a flow-matching visuomotor policy. The policy receives RGB images from three camera views at two time steps 0.1\,s apart, along with the 6 joint angles and gripper opening. The overhead and side images are resized to $96\times120$ pixels and the wrist images to $72\times120$ pixels. The policy uses a ResNet-18 encoder trained from scratch with GroupNorm and spatial softmax. It predicts 16-step action chunks of 6 joint targets and one gripper target at 30\,Hz using 10 Euler integration steps. We use visual and temporal augmentation and sample scenes uniformly during training. We train the policies for 20k steps for \textit{Rolling Ball} and \textit{Moving Basket}, and 10k steps for \textit{Bouncing Ball}, with a batch size of 64.

\textbf{Real-time execution.}
Camera delay is 40--70\,ms and policy inference takes about 110\,ms. We run four concurrent inference requests, each predicting a chunk that starts three frames (100\,ms) after the request. Joint and gripper targets are motion-limited, streamed at 100\,Hz, and sent two frames ahead to compensate for tracking lag. Simulation evaluation reproduces the same delays and control loop. We run 20 real-robot trials per policy.
\subsection{Baselines}

We compare our framework with two alternative approaches: using the frontier agent to directly control the robot or to develop an RL policy.

\textbf{Direct agentic control.}
The frontier agent directly controls the robot in real time, using the same observations and action interface as in frozen simulation. This baseline evaluates whether the agent can perform dynamic manipulation despite its reasoning latency.

\textbf{Agentic RL.}
The frontier agent autonomously develops and trains an RL policy in simulation, with access to privileged simulation state and the same task and scene information given to the agent in our framework. The agent selects the RL algorithm, designs the reward function, and implements the training of a pixel-based RL policy that takes RGB observations as input. We evaluate two token budgets: the same budget used for demonstration collection in our framework and three times that budget. The resulting RL policies are directly evaluated without policy distillation, using the same sim-to-real techniques as our framework.

\section{Results and Analysis}
\label{sec:results}

\subsection{Main Results}
\label{sec:main_results}

\begin{table}[t]
    \centering
    \caption{Real-world success rates over 20 trials per method and task.
Our framework outperforms all baselines across tasks. See
\Cref{sec:rl_analysis} for further analysis of agentic RL performance.}
    \label{tab:main_results}
    \resizebox{\columnwidth}{!}{
    \begin{tabular}{lccc}
    \toprule
    Method & Rolling Ball & Moving Basket & Bouncing Ball\\
    \midrule
    Direct agentic control
    & 0\%
    & 0\%
    & 0\% \\
    Agentic RL (1$\times$token)
    & 0\%
    & 50\%
    & 0\% \\
    Agentic RL (3$\times$token)
    & 0\%
    & 5\%
    & 0\% \\
    TSAF (w/o augmentation)
    & 50\%
    & 45\%
    & 20\% \\
    TSAF (w/o patching)
    & 70\%
    & 45\%
    & 0\% \\
    TSAF (ours)
    & \textbf{75\%}
    & \textbf{65\%}
    & \textbf{45\%} \\
    \bottomrule
    \end{tabular}}
\end{table}

\textbf{Dynamic manipulation performance.}
Table~\ref{tab:main_results} summarizes our framework's performance across three dynamic manipulation tasks.
Despite differences in object dynamics and timing requirements, our framework learns real-time policies that succeed in the real world using only 20 successful agent demonstrations per task.
This requires neither expert human demonstrations nor task-specific reward design.

\textbf{Direct agentic control.}
Direct agentic control fails across all three tasks.
With a reasoning latency of a few seconds per decision,
even appropriate actions may be executed too late.
Yet the same agent successfully performs these tasks
when allowed to freeze the simulation during reasoning.
This contrast highlights reasoning latency as a key
bottleneck in applying frontier agents to dynamic
manipulation.

\phantomsection
\label{sec:rl_analysis}
\textbf{Comparison with agentic RL.}
As shown in Table~\ref{tab:main_results}, the agentic RL baseline struggles with \textit{Rolling Ball} and \textit{Bouncing Ball} even with three times our agent token budget.

\textit{Moving Basket} appears to be an exception, with agentic RL
achieving 50\% real-world success under the same token budget.
However, the RL policy waits at a fixed location and drops the cube,
whereas our policy actively tracks the basket and tosses
the cube to intercept it.

With three times the token budget, the real-world success rate drops to 5\% despite simulation success increasing from 37\% to 95\%, suggesting that the RL exploits simulator-specific properties rather than learning transferable actions.

These results suggest that using frontier agents as
demonstrators rather than RL developers yields more
transferable policies under limited token budgets.

\subsection{Ablation Studies}
\label{sec:ablation}

In this section, we investigate the effectiveness of our demonstration augmentation and background patching techniques in improving real-world policy performance.

\textbf{Effect of demonstration augmentation.}
Given the cost of collecting agent demonstrations, we investigate whether augmenting existing demonstrations can improve policy performance without additional agent queries.
As shown in Table~\ref{tab:main_results}, demonstration augmentation improves real-world performance across all three tasks.
These results highlight the importance of demonstration diversity for dynamic manipulation.

\textbf{Effect of background patching.}
To evaluate the effectiveness of background patching
(Sec.~\ref{sec:deploy}), we deploy the policies
with and without patching the real background with
its simulated counterpart.
As shown in Table~\ref{tab:main_results}, background
patching improves real-world performance across all tasks.

The improvement is particularly large for \textit{Bouncing Ball},
where background patching increases the success rate from 0\% to 45\%. In this task, the ball is released from above and casts moving shadows on the scene, creating visual differences between simulation and reality. These results suggest that background patching improves robustness to differences in lighting and shadows between simulation and reality.

\subsection{Analysis}
\label{sec:analysis}

\textbf{Agentic real-to-sim reconstruction.}
For the \textit{Rolling Ball} task, the agent starts by fitting the ball's
motion and then refines the camera poses to align the rendered views with
the real recordings (\myfig{fig:real2sim_quantitative}).
These early refinements produce modest gains in
SSIM across the three camera views. The largest gain occurs at iteration
$48$, when the agent matches color and exposure. The overhead and wrist
renderings look visibly closer to the real images, and mean SSIM rises
from $0.715$ to $0.840$ in that step. The final reconstruction reaches
$0.849$, up from $0.685$ for the initial fit.

\begin{figure}[t]
    \centering
       \includegraphics[width=\linewidth]{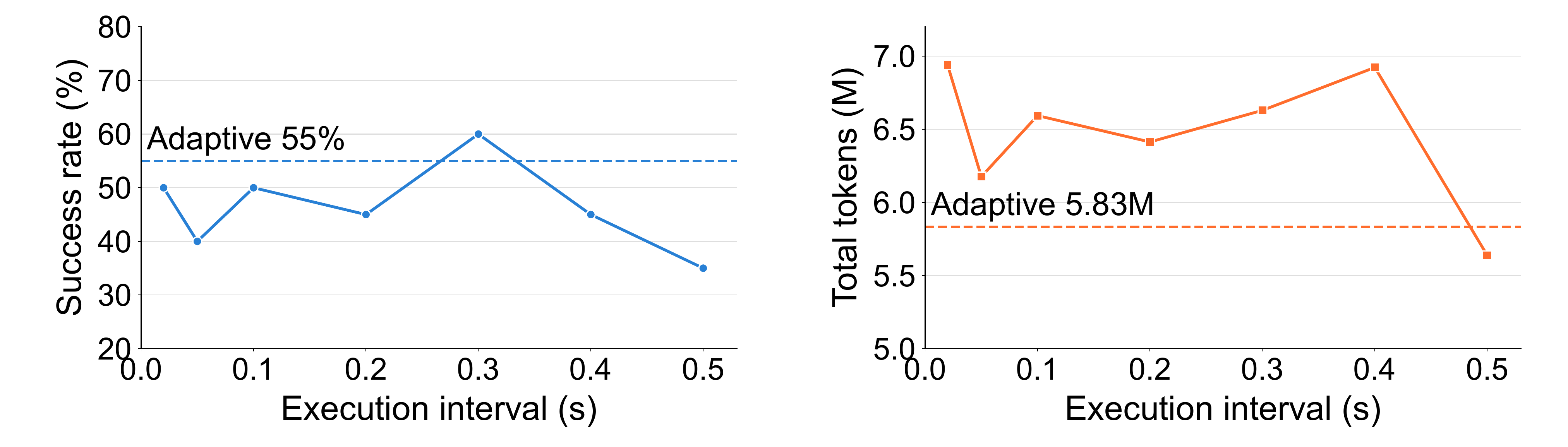}

    \caption{
    \textbf{Demonstration success and token use under fixed and adaptive execution intervals.}
    Each setting is evaluated over 20 attempts on \textit{Rolling Ball}. The horizontal axis gives the simulated execution time advanced per decision for the seven fixed settings. The left panel shows demonstration success rate and the right panel shows total tokens consumed across all 20 attempts. Dashed lines mark adaptive execution duration, which achieves a near-best success rate while consuming fewer tokens than most fixed execution intervals, offering a favorable trade-off without manual tuning of the execution interval.
    }
    \label{fig:adapt_interval}
\end{figure}

\textbf{Adaptive freezing intervals.}
Freezing the simulation allows the agent to reason
without time pressure, but each decision still
consumes tokens.
Since some stages of a task require more frequent
decisions than others, we allow the agent to determine
the execution interval.

Figure~\ref{fig:adapt_interval} compares adaptive intervals with seven fixed execution intervals over 20 attempts per setting. Increasing the decision frequency does not necessarily improve the demonstration success rate. Adaptive intervals achieve success comparable to the best fixed interval at a lower token cost and outperform most others on both metrics.
We observe that the agent chooses longer intervals
when waiting for the object and shorter intervals
when approaching or intercepting it.
This highlights the benefit of allowing the agent to decide not only what action to take, but also when to reason.

\section{Discussion}
\label{sec:conclusion}
\textbf{Limitations.}
The effectiveness of our framework depends on how well
the reconstructed simulation captures the real-world
environment, both physically and visually.
On the physical side, objects with complex dynamics,
such as deformable objects, remain difficult to reconstruct.
On the visual side, our approach assumes a largely static workspace background. Background
patching becomes less effective under complex lighting
conditions or when many objects move.

\textbf{Conclusion.}
Frontier agents are competent but slow robot operators,
and the real world does not wait for them.
A reconstructed simulation can wait for them.
By pausing time while the agent reasons, we turn its
reasoning capabilities into demonstrations of dynamic
manipulation.
Distilling these demonstrations into policies that account
for real-world latencies enables real-time execution
on physical robots.
Starting from only a recording of the scene and a task
description, our framework successfully learns policies for dynamic manipulation tasks without human demonstrations,
task-specific reward design, or task-specific planners.

\section*{Acknowledgments}
We thank Jing-Wen Chen, Yu-Hsiang Fu, and Hsi-Chun Cheng for their help with the human teleoperation experiments.

\bibliographystyle{plainnat-oneauthor}
\bibliography{cleaned_references}

\end{document}